\documentclass{article}

 \usepackage[main,final]{neurips_2025}
 \makeatletter
\renewcommand{\@noticestring}{%
  39th Conference on Neural Information Processing Systems (NeurIPS 2025).
  Workshop: MedEurIPS%
}
\makeatother
\usepackage{amsmath} 
\usepackage{graphicx}  
\usepackage{booktabs}

\usepackage[utf8]{inputenc} 
\usepackage[T1]{fontenc}    
\usepackage{hyperref}       
\usepackage{url}            
\usepackage{booktabs}       
\usepackage{amsfonts}       
\usepackage{nicefrac}       
\usepackage{microtype}      
\usepackage{xcolor}         
\usepackage{bm}

\title{An Efficient One-Shot Federated Medical Imaging via Variational Inference Parametric Feature Transfer}

\author{%
  Omid Orang, Pedro H. Barros, 
  Giulia Zanon de Castro, Frederico Gadelha Guimarães\\
  Future Lab, Department of Computer Science,
  Federal University of Minas Gerais, Belo Horizonte, Brazil\\
  \texttt{\{omid.orang, pedro.barros\}@dcc.ufmg.br},
  \texttt{\{giuliaz, fredericoguimaraes\}@ufmg.br}
}
\begin{document}

\maketitle

\begin{abstract}
This study introduces a one-shot federated technique for medical imaging called FBPFT-VI, a Variational Inference parametric feature-transfer approach. Each client freezes an Attention-MobileNetV2 encoder to extract features, then fits a variational posterior over its class-conditional feature statistics and transmits only the posterior parameters. The server samples synthetic features from these posteriors and trains a cosine classifier head, using Variational Inference to combine client contributions in a single aggregation round. Across multiple medical imaging benchmarks under IID and heterogeneous settings, FBPFT-VI improves the communication–accuracy trade-off. 
 
\end{abstract}

\section{Introduction}

Federated learning (FL) enables collaborative model training without centralizing data by keeping raw samples on devices and exchanging only model updates with a server~\citep{JakubKonecnFL2016,PKMcMahan2021}. Although multi-round algorithms such as FedAvg and FedProx~\citep{McMahan2016,MLSYS2020_1f5fe839} achieve strong performance, they incur heavy communication and synchronization costs, suffer from straggler and security issues, and increase the attack surface~\citep{fedfisher2024}. One-shot FL mitigates these limitations by performing a single aggregation round~\citep{guha2019oneshotfederatedlearning,wang2025multimodaloneshotfederatedensemble}, yet existing approaches based on knowledge distillation~\citep{gong2021ensemble,li2020practical,Zhang2022,fedfisher2024} or neuron-matching/model-fusion~\citep{ainsworth2022git,entezari2021role,choshen2022fft,Jin2022DatalessKF} remain sensitive to client heterogeneity and often depend on public data or exposed features. 
Recent progress in parametric feature transfer (PFT)~\citep{beitollahi2024PFT} addresses this by summarizing client feature distributions with compact probabilistic models for server-side synthetic training. We propose \textbf{FBPFT-VI}, a variational inference, one-shot FL framework in which each client fits a variational posterior over class-conditional features from a neural network. These posteriors capture epistemic uncertainty and transmit only variational parameters, preserving privacy and efficiency. The server then samples synthetic embeddings from the aggregated variational posteriors to train a cosine classifier head, achieving superior accuracy and robustness under IID and heterogeneous medical imaging scenarios.

\section{Methodology}
\label{method}

We introduce a one-shot FL model that aggregates an encoder neural network once and trains only a server-side cosine classifier on synthetic features, never sharing raw samples. Each client $u_k$ with a local dataset $\mathcal{X}_k$ optimizes an embedding network $f_{\theta_k}:\mathbb{R}^{H\times W\times C} \to \mathbb{R}^d$ so that normalized latent features $\hat{\bm z}=\bm z/\|\bm z\|_2$ align with class proxies~\citep{movshovitz2017no}. Specifically, with classes proxies $\mathcal{P}_k = \{\hat{\bm p}_{k, c}\}_{c=1}^C$ for client $k$ and temperature $\tau>0$, the local objective for a sample $x$ with class $y$ is
$$
\mathcal{L}_{\mathrm{proxy}}(\theta_k)
=\mathbb{E}_{(\bm x,y)\sim\mathcal{X}_k}\!\left[
-\log \frac{\exp\{\langle \hat{\bm z},\hat{\bm p}_{k, c}\rangle/\tau\}}
{\sum_{c=1}^{C}\exp\{\langle \hat{\bm z},\hat{\bm p}_{k, y}\rangle/\tau\}}
\right],\qquad \hat{\bm z}=\frac{f_{\theta_k}(\bm x)}{\|f_{\theta_k}(\bm x)\|_2}.
$$

Our \textbf{major} novelty is to propose a variational inference to estimate the class proxies. To summarize local distributions without exposing per-example embeddings, each client fits per-class mean-field Gaussians in the feature space of $f_{\theta}$ for class $c$,
$
q_{k,c}(\bm z)=\mathcal{N}(\bm\mu_{k,c},\bm\Sigma_{k,c})$, $\bm\Sigma_{k,c}=\mathrm{Diag}(\bm\sigma_{k,c}^2)
$.
To enable efficient stochastic optimization over the latent proxy distributions, we apply the reparameterization trick~\citep{barros2024variational}. Specifically, each proxy sample $\bm{p}_{k,c}$ is obtained as
$
\bm{p}_{k,c} = \bm{\mu}_{k,c} + \bm{\sigma}_{k,c} \odot \bm{\epsilon}$, where $\bm{\epsilon} \sim \mathcal{N}(0, \mathbf{I}).
$
Let $\mathcal{P}$ be the client proxies and write the Boltzmann likelihood $p_\theta(\mathcal{X}_k\mid\mathcal{P})\propto \exp\{-\mathcal{L}_{proxy}(\mathcal{X}_k)/\alpha\}$ with constant $\alpha>0$, the direct posterior inference is intractable~\citep{kingma2022VAE}, so we adopt a server-as-prior strategy and minimize, for client $u_k$,
$
\mathcal{L}_k(\{\mathcal{P}_k, \theta_k\}; s)\ =\ \mathbb{E}_{q_{k, c}}\big[\mathcal{L}_{proxy}(\mathcal{X}_k)\big]\ +\ \alpha\,\mathrm{KL}\big(q_{\phi_k}(\mathcal{P})\|\mathcal{N}(0, \mathbf{I})\big).
$

After local optimization, each client $k$ transmits its posterior parameters $\{\bm{\mu}_{k,c}, \bm{\sigma}_{k,c}\}_{c=1}^C$ to the server. 
Instead of directly averaging weights as in FedAvg, the server combines all received proxy distributions into a single \textit{multimodal global distribution}
$
q_{\mathrm{global}}(\bm z \mid c) = \bigcup_{k=1}^{K} q_{k,c}(\bm z),
$
which represents the ensemble of client knowledge across heterogeneous models and data. 
From this global mixture, the server samples synthetic feature embeddings $\tilde{\bm z}\!\sim\!q_{\mathrm{global}}(\bm z\mid c)$ and uses them to train a one-layer cosine classifier head.

\section{Experimentation}
\label{experiment}

\begin{table}
\centering
\caption{Comparative IID Performance (\%) on Eight Datasets. The best results for each dataset are highlighted in \textbf{bold}, and the second-best results are \underline{underlined}.}
\label{tab:fl_medmnist_results}
\resizebox{\textwidth}{!}{%
\begin{tabular}{lccccccccc}
\toprule
\textbf{Method} & Blood & Derma & Oct & Path & Tissue & RSNA & Diabetic & ISIC  \\
\midrule
FedAvg~\citep{McMahan2016}        & 93.51 & 74.61 & 75.60 & 84.54 & 63.64 & 88.16 & 49.04 & 62.88 \\
\midrule
FedAvg(1)                         & 13.74 & 66.88 & 25.00 &  5.86 & 32.07 & 78.65 & 35.60 & 38.05 \\
DAFL~\citep{chen2019data}              &  7.13 & 66.43 & 25.00 &  7.63 & 11.55 & 50.55 & 22.63 & 14.51  \\
DENSE~\citep{Zhang2022}            & 39.37 & 66.93 & 33.80 & 21.89 & 21.35 & 55.06 & 23.51 & 13.69  \\

FedISCA\citep{KANG2025103714}                          & \underline{87.99} & \underline{70.12} & 70.20 & \underline{84.18} & \textbf{61.90} & \underline{85.34} & 40.08 & 48.39  \\
E\text{-}FedISCA\citep{KANG2025103714}                 & 87.31 & \textbf{71.47} & \underline{71.30} & 79.48 & \underline{57.96} & \textbf{85.46} & \underline{41.32} & \underline{51.17}  \\
\midrule
FBPFT-VI   & \textbf{88.86} & 67.38 &\textbf{81.20}  &\textbf{88.34}  &57.64 & 84.49 & \textbf{49.54} &  \textbf{68.99}  \\
\bottomrule
\end{tabular}%
}
\end{table}

\textbf{FL settings:} We simulated an FL environment with five clients, each using a \textbf{MobileNetV2} backbone with trainable convolutional layers and a 128-dimensional embedding space. Datasets were partitioned following~\citep{KANG2025103714} into three settings: (i) Dirichlet non-IID with $\alpha=0.3$, (ii)$\alpha=0.6$, and (iii) IID with 5 clients for balanced data. Each client trained locally for 8 epochs using Adam (lr=3$\times$10$^{-4}$), followed by 30 epochs of head fine-tuning (lr=10$^{-3}$, weight decay=10$^{-4}$). Variational inference with a diagonal Gaussian posterior was applied using 1500 steps (lr=5$\times$10$^{-3}$). Aggregation was performed in a \textit{single communication round}, and the resulting probabilistic embeddings were used for evaluation.

\begin{table}
\centering
\caption{Classification accuracy (\%) on five datasets with different heterogeneity levels. The best results for each dataset are highlighted in \textbf{bold}, and the second-best results are \underline{underlined}.}
\label{tab:dirichlet_heterogeneity}
\resizebox{\linewidth}{!}{%
\begin{tabular}{lccccc c ccccc} 
\toprule
 & \multicolumn{5}{c}{Dirichlet ($\alpha=0.6$)} & & \multicolumn{5}{c}{Dirichlet ($\alpha=0.3$)} \\
\cmidrule(lr){2-6} \cmidrule(lr){8-12} 
Method & Blood & Derma & Oct & Path & Tissue & & Blood & Derma & Oct & Path & Tissue \\
\midrule
FedAvg~\citep{McMahan2016}      & 93.60 & 72.72 & 76.50 & 81.48 & 55.61 & & 87.49 & 69.88 & 73.50 & 77.52 & 53.26 \\
\midrule
FedAvg(1)                       & 18.24 & 66.88 & 25.00 &  5.86 & 32.07 & & 16.92 & 10.97 & 25.00 &  5.86 & 32.07 \\
DAFL~\citep{chen2019data}        &  7.13 & 66.88 & 34.40 & 14.97 & 39.15 & &  7.13 & 13.62 & 25.00 & 18.64 & 45.00 \\
DENSE~\citep{Zhang2022}          & 34.52 & 67.78 & 39.40 & 30.31 &  9.47 & & 30.78 & 12.77 & 25.80 & 19.87 &  9.33 \\
FedISCA~\citep{KANG2025103714}   & \underline{82.90} & \underline{69.83} & \underline{68.60} & \underline{82.92} & \underline{53.04} & & \underline{46.59} & 15.91 & 60.50 & 79.25 & \underline{51.00} \\
E\text{-}FedISCA~\citep{KANG2025103714}
                                & \textbf{83.10} & \textbf{69.68} & 66.20 & 78.51 & 52.87 & & 45.86 & \underline{16.96} & \underline{61.60} & \underline{73.40} & 48.45 \\
\midrule
FBPFT-VI   (Our model)              & 82.17 & 63.39 & \textbf{79.40} & \textbf{89.21} & \textbf{55.51} & & \textbf{83.51} & \textbf{62.24} & \textbf{76.00} & \textbf{87.08} & \textbf{56.46} \\

\bottomrule
\end{tabular}%
}
\end{table}

\textbf{Results:} Table~\ref{tab:fl_medmnist_results} summarizes the IID, and our proposed FBPFT-VI outperformed existing FL baselines, achieving the best accuracy on six (out of eight) datasets. Thus, OCT and Path reached 81.20\% and 88.34\%, respectively, surpassing FedISCA~\citep{KANG2025103714} and E-FedISCA. Besides, FedAvg if the standard multi-round version, while FedAvg(1) denotes its one-shot variant. Among the one-shot methods, FBPFT-VI achieved the highest overall performance, outperforming DAFL~\citep{chen2019data} and DENSE~\citep{Zhang2022}.
To evaluate robustness under non-IID data, we used Dirichlet distributions with $\alpha=0.6$ and $\alpha=0.3$, as shown in Table~\ref{tab:dirichlet_heterogeneity}. As expected, accuracy decreased with stronger heterogeneity (smaller $\alpha$). Under moderate heterogeneity ($\alpha=0.6$), FBPFT-VI achieved the best performance on OCT (79.40\%) and Path (89.21\%), while under high heterogeneity ($\alpha=0.3$) it surpassed all baselines across four (out of five) datasets.
For model heterogeneity experiments (Table~\ref{tab:model_heterogeneity}), we followed the setup of~\citet{KANG2025103714}, where clients used ResNet34, WRN-16-2, VGG16 (BN), and VGG8 (BN). We replaced ResNet18 with our MobileNet-Attention model for one client to represent architectural diversity better. Under this configuration, FBPFT-VI achieved superior accuracy across four (out of five) datasets, especially on Path (93.65\%) and OCT (81.10\%) in IID conditions, and maintained top performance even with strong heterogeneity ($\alpha=0.3$). These results indicate that our feature-based parameter fusion effectively integrates information from clients with different model capacities.
Scalability analysis (Table~\ref{tab:iid_20clients}) was conducted by increasing the number of clients from 5 to 20 under IID settings. Although accuracy decreased due to increased communication diversity, FBPFT-VI remained competitive. The two-shot variant further improved performance, for instance, achieving 82.50\% on OCT (while keeping communication costs low).

\begin{table}
\centering
\caption{Classification performance (\%) across five datasets under the model heterogeneity. The best results for each dataset are highlighted in \textbf{bold}, and the second-best results are \underline{underlined}.}
\label{tab:model_heterogeneity}
\resizebox{\textwidth}{!}{%
\begin{tabular}{lcccccccccccccccc} 
\toprule
 & \multicolumn{5}{c}{IID} & \multicolumn{5}{c}{Dirichlet ($\alpha=0.6$)} & \multicolumn{5}{c}{Dirichlet ($\alpha=0.3$)} \\
\cmidrule(lr){2-6}\cmidrule(lr){7-11}\cmidrule(lr){12-16}
Method & Blood & Derma & Oct & Path & Tissue & Blood & Derma & Oct & Path & Tissue & Blood & Derma & Oct & Path & Tissue \\
\midrule
DAFL~\citep{chen2019data}  & 7.13 & 65.69 & 25.00 & 15.72 & 35.66 & 7.13 & 67.21 & 37.10 & 28.15 & 39.54 & 7.13 & 13.47 & 45.30 & 29.68 & 19.54 \\
DENSE~\citep{Zhang2022}& 46.86 & \underline{66.88} & 44.00 & 33.08 & 38.28 & 23.47 & \underline{67.93} & 40.70 & 28.68 & 36.70 & 34.67 & 13.42 & 44.00 & 39.37 & 38.37 \\
FedISCA \citep{KANG2025103714}             & 87.96 & 71.17 & 70.00 & \underline{83.02} & \textbf{61.74} & \underline{73.43} & \textbf{69.23} & \underline{64.80} & \underline{82.73} & 51.95 & 44.20 & 16.61 & \underline{62.00} & \underline{72.26} & 43.80 \\
E\text{-}FedISCA \citep{KANG2025103714}      & \underline{88.31} & \textbf{71.72} & \underline{71.00} & 80.04 & 58.96 & 72.76 & \textbf{69.23} & 64.60 & 80.84 & \underline{52.04} & \underline{47.18} & \underline{16.01} & 58.90 & 72.17 & \underline{43.19} \\
\midrule
FBPFT-VI  (Our model)     & \textbf{94.12} & 66.58 & \textbf{81.10} & \textbf{93.65} & \underline{60.81} & \textbf{89.54} & 57.66 & \textbf{79.50} & \textbf{92.84} &\textbf{55.23}  & \textbf{89.74} & \textbf{65.74} & \textbf{78.00} & \textbf{91.34} & \textbf{56.30} \\
\bottomrule
\end{tabular}%
}
\end{table}

\begin{table}
\centering
\caption{Classification accuracy (\%) of 20 clients across five datasets under IID settings. The best results for each dataset are highlighted in \textbf{bold}, and the second-best results are \underline{underlined}.}
\label{tab:iid_20clients}
\resizebox{0.9\textwidth}{!}{%
\begin{tabular}{lccccc}
\toprule
Method & Blood & Derma & Oct & Path & Tissue \\
\midrule
FedISCA (20 clients)           & 78.31 & 69.23 & 67.20 & 84.57 & 56.93 \\
E\text{-}FedISCA (20 clients)  & 79.07 & 69.18 & 64.50 & 81.45 & 54.62 \\
E\text{-}FedISCA (20 clients) 2-shot & 86.23 & 69.48 & 69.80 & 83.19 & 58.57 \\
\midrule
FBPFT-VI (20 clients)  & 76.82 & 64.04& 78.80 & 86.98 & 54.13 \\
FBPFT-VI (20 clients) 2-shot  &85.91  & 63.24& 82.50 & 84.85 & 54.02
\\
\bottomrule
\end{tabular}%
}
\end{table}

\section{Conclusion}

This work presented \textbf{FBPFT-VI}, a variational one-shot FL framework for medical imaging that transfers variational inference class-conditional feature distributions instead of raw data. By modeling client knowledge as variational posteriors and training a cosine classifier on sampled synthetic embeddings, FBPFT-VI achieves efficient, privacy-preserving aggregation while capturing epistemic uncertainty. Experiments on eight medical datasets show consistent improvements over both one-shot and two-round baselines under IID, non-IID, and heterogeneous settings, showing that Bayesian feature modeling offers an effective trade-off between privacy, communication efficiency, and accuracy in federated medical learning.


\section*{Acknowledgment}
This work was supported by the Brazilian agencies CNPq (Grants no. 304856/2025-8, ``Collaborative Machine Learning and Privacy Protection'' and 308380/2025-8) and CAPES through the Academic Excellence Program (PROEX). It is also partially funded by the UFMG--Fundep R\&D\&I agreement on Federated Machine Learning for Connected Vehicles, and by Kunumi and Embrapii (Project PDCC-2602.0044).

\bibliographystyle{IEEEtranN}
\bibliography{bibliography}

\end{document}